\documentclass[journal]{IEEEtran}
\usepackage{amsmath}
\usepackage{newtxmath}
\usepackage{stfloats}
\usepackage{url}
\usepackage{graphicx}
\usepackage{capt-of}
\usepackage{booktabs}
\usepackage{tabularx}
\usepackage{multirow}
\usepackage{colortbl}
\usepackage{cite}
\usepackage{hyperref}
\hypersetup{hypertexnames=false}
\usepackage{placeins}
\usepackage{flushend}
\usepackage{microtype}

\newcommand{\bestcell}[1]{\textbf{#1}}
\newcommand{\secondcell}[1]{#1}
\newcommand{\thirdcell}[1]{#1}
\newcommand{\fourthcell}[1]{#1}
\newcommand{\fifthcell}[1]{#1}

\AtBeginDocument{%
  \setlength{\abovedisplayskip}{5pt plus 1pt minus 1pt}%
  \setlength{\belowdisplayskip}{5pt plus 1pt minus 1pt}%
  \setlength{\abovedisplayshortskip}{3pt plus 1pt minus 1pt}%
  \setlength{\belowdisplayshortskip}{3pt plus 1pt minus 1pt}%
}

\begin{document}

\title{SculptGS: Sculpting Gaussian Scene Edits into Refined Meshes}

\author{Bingzhi~Fan, Wei~Jing, Yaoteng~Zhang, Zhitong~Xiong, and~Qi~Wang,~\IEEEmembership{Senior~Member,~IEEE}%
\thanks{Bingzhi Fan and Yaoteng Zhang are with the School of Computer Science, Northwestern Polytechnical University, Xi'an 710072, China (e-mail: fbzahwy6340@gmail.com; zhang\_yt@mail.nwpu.edu.cn).}%
\thanks{Wei Jing is with the National Elite Institute of Engineering, and the School of Artificial Intelligence, Optics and Electronics (iOPEN), Northwestern Polytechnical University, Xi'an 710072, China (e-mail: wei\_adam@mail.nwpu.edu.cn).}%
\thanks{Zhitong Xiong and Qi Wang are with the School of Artificial Intelligence, Optics and Electronics (iOPEN), Northwestern Polytechnical University, Xi'an 710072, China (e-mail: zhitong.xiong@tum.de; crabwq@gmail.com). (\textit{Corresponding author: Qi Wang.})}%
}

\markboth{IEEE TRANSACTIONS ON MULTIMEDIA}%
{SculptGS: Sculpting Gaussian Scene Edits into Refined Meshes}

\IEEEaftertitletext{%
\begin{center}
  \includegraphics[width=0.98\textwidth]{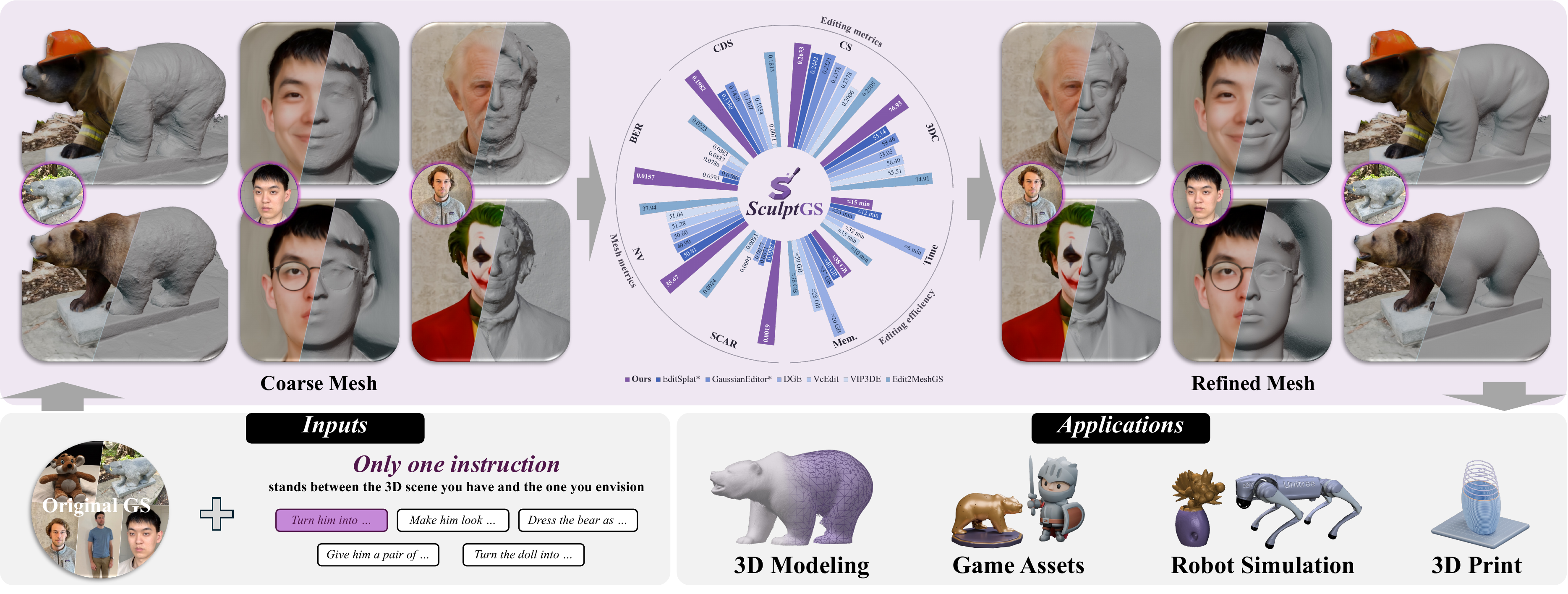}
  \captionof{figure}{\textbf{Overview and applications of SculptGS.} Given a Gaussian scene and an editing instruction, SculptGS edits the scene and refines the extracted coarse mesh. The visual examples and central comparison highlight improved editing quality and geometric detail, bringing mesh geometry into closer agreement with the edited appearance. The refined meshes support 3D modeling, game asset creation, scene integration in robot simulators, and slicing previews for 3D printing.}
  \label{fig:teaser}
\end{center}
\vspace{-0.6em}
}

\maketitle

\begin{abstract}
3D scene editing enables users to modify existing 3D content through instructions, providing a convenient way to create 3D assets. Reconstructing edited scenes into refined meshes can further enhance visual realism in game asset creation and shape fidelity in 3D printing. However, existing 2D-prior-guided Gaussian editing methods rely on indirect image supervision that under-constrains local surface deformation, making it difficult to obtain refined meshes. To address this limitation, we propose SculptGS, a 3D scene editing framework that shifts fine geometric sculpting from indirect Gaussian optimization to direct mesh deformation. SculptGS first performs high-fidelity Gaussian scene editing to generate rich appearance details and reconstructs a coarse mesh. Building upon this coarse mesh, we design the MegaSculpt module, which applies spectrally screened normal-anchored deformation to decouple high-frequency local sculpting from low-frequency structural preservation and translate appearance details into refined meshes. We further introduce Gaussian Edit Consensus (GEC) to directly regulate Gaussian primitives via multi-view supervision reliability, providing dependable visual guidance for MegaSculpt to sculpt local details. Experimental results demonstrate that SculptGS achieves improvements of 9.3\% and 28.0\% in edited appearance quality and mesh quality, respectively, over the corresponding second-best methods, validating the superiority of our approach. Code: \url{https://github.com/fbzahwy/SculptGS}.
\end{abstract}

\begin{IEEEkeywords}
3D scene editing, Gaussian splatting, mesh refinement.
\end{IEEEkeywords}
 
\section{Introduction}

3D scene editing aims to modify the appearance and shape of existing 3D content according to user instructions, facilitating character customization, digital sculpting, and 3D asset creation \cite{haque2023instruct,dinh2025geometry}. The quality of these edited 3D assets depends closely on accurately representing local details \cite{chen2024text}. By explicitly modeling surface contours and local geometry, refined meshes enhance shading and visual realism in 3D game assets while improving shape fidelity for 3D-printed objects \cite{livesu20173d}. Therefore, faithfully translating local details from the edited appearance into refined meshes is essential for extending 3D scene editing beyond novel-view rendering toward practical 3D asset production and physical fabrication.

% Traditional mesh editing methods \cite{sorkine2004laplacian,yu2004mesh,sorkine2007rigid,sumner2007embedded,jacobson2011bounded} primarily rely on geometric optimization techniques, such as Laplacian constraints and local rigidity constraints, to deform surfaces, but they depend on predefined geometric controls, making it difficult to generate local details. Generative mesh editing methods \cite{yoo2024plausible,chen2024text,barda2024magicclay,kim2025meshup,dinh2025geometry} further introduce visual priors from generative models \cite{xu2024inversionfree,zhang2023adding,blattmann2023stable} to guide mesh deformation, constructing image-space supervision losses through differentiable rendering and iteratively optimizing geometry, but such indirect supervision can lead to implausible deformations. With advances in Gaussian Splatting \cite{kerbl20233d,huang20242d}, Gaussian-based scene editing \cite{chen2024gaussianeditor,chen2024dge,lee2025editsplat,chen2026fast} has emerged as a prominent paradigm due to its flexible scene representation and high-fidelity rendering. Although these methods produce rich visual details in rendered views, they primarily rely on image-space supervision to optimize scene appearance and lack direct constraints on local surface deformation, making it difficult to reconstruct refined meshes. Therefore, translating appearance edits into refined meshes remains an important challenge in 3D scene editing.
Traditional mesh editing methods \cite{sorkine2004laplacian,yu2004mesh,sorkine2007rigid,sumner2007embedded,jacobson2011bounded} primarily rely on geometric optimization techniques, such as Laplacian and local rigidity constraints, to deform surfaces. Such methods depend on predefined geometric controls and struggle to generate new local details. Generative mesh editing methods \cite{yoo2024plausible,chen2024text,barda2024magicclay,kim2025meshup,dinh2025geometry} further introduce visual priors from generative models \cite{xu2024inversionfree,zhang2023adding,blattmann2023stable} to guide mesh deformation via differentiable rendering. These methods are mostly designed for small-scale, single-component meshes and lack structural stabilization against low-frequency drift on noisy, million-scale scene meshes. With advances in Gaussian Splatting \cite{kerbl20233d,huang20242d}, Gaussian-based scene editing \cite{chen2024gaussianeditor,chen2024dge,lee2025editsplat,chen2026fast} has emerged as a prominent paradigm due to its flexible scene representation and high-fidelity rendering. These methods primarily rely on indirect image supervision, which fails to constrain local surface deformation, leading to the degradation of local mesh details. Some methods \cite{turkulainen2025dn,fan2026edit2meshgs} introduce additional geometric losses to alleviate this issue, yet still suffer from localized Gaussian distortions, resulting in spurious local undulations on the mesh surface. Therefore, reliably translating appearance edits into refined meshes remains an open challenge in 3D scene editing.

% To address this challenge, we propose SculptGS, which integrates Gaussian scene editing with mesh optimization to translate appearance edits into refined meshes. SculptGS first edits the Gaussian scene according to user instructions, leveraging high-fidelity rendering to produce rich visual details, and reconstructs a coarse mesh with high-fidelity appearance from the edited Gaussian scene. 
% Since the coarse mesh still lacks sufficient geometric detail to accurately represent local detail changes in the edited appearance, we introduce MegaSculpt, which uses Lotus-2 \cite{he2025lotus} to extract normal priors from multi-view renderings of the coarse mesh and incorporates them into mesh deformation. MegaSculpt uses the coarse mesh as a reference, constrains local rotations using the normal priors, and solves for the corresponding vertex displacements, while employing distributed anchoring to preserve the overall structure. In this way, MegaSculpt accurately sculpts local details from the edited appearance into the mesh. Since the quality of the edited appearance directly impacts the reliability of the extracted normal priors and thus the accuracy of local detail sculpting, we further introduce Gaussian Edit Consensus (GEC). GEC evaluates the stability of Gaussian updates across views and adaptively modulates them, providing more reliable visual guidance for MegaSculpt to sculpt local details.
% As illustrated in Fig.~\ref{fig:teaser}, SculptGS accurately sculpts local details from the edited appearance into high-quality refined meshes.
To address this challenge, we propose SculptGS, a 3D scene editing framework designed to generate refined meshes. As illustrated in Fig.~\ref{fig:teaser}, SculptGS first edits the Gaussian scene according to user instructions to produce rich appearance details and reconstructs a coarse mesh from the edited scene. To sculpt fine details from the edited appearance into the mesh, we propose MegaSculpt. MegaSculpt fuses multi-view normal priors from Lotus-2 \cite{he2025lotus} with confidence weighting to guide local surface rotations. Meanwhile, we introduce a spectral screening operator that modulates the frequency response of the global solve to decouple high-frequency local deformation from low-frequency structural preservation, thereby enabling MegaSculpt to sculpt fine local details while stabilizing million-scale scene meshes. Since the quality of extracted normal priors depends directly on the consistency of the edited appearance, we further introduce Gaussian Edit Consensus (GEC). GEC models the consistency of multi-view editing directions for Gaussian primitives to suppress cross-view supervision conflicts, improving scene appearance consistency and ensuring reliable normal priors for MegaSculpt.

Our main contributions are summarized as follows:

% \begin{itemize}
%     \item We propose SculptGS, a framework that integrates high-fidelity Gaussian scene editing with mesh optimization to translate appearance edits into refined meshes. Experiments demonstrate improvements of 9.3\% in edited appearance quality and 28.0\% in mesh quality over the corresponding second-best methods.
%
%     \item We design MegaSculpt to leverage normal priors extracted from the edited appearance to guide local deformation, while employing distributed anchoring to preserve the overall structure and accurately sculpt local details into the mesh.
%
%     \item GEC is introduced to filter unreliable multi-view supervision and regulate per-Gaussian optimization, strengthening visual cues for MegaSculpt to sculpt fine local details.
% \end{itemize}
\begin{itemize}
    \item We propose SculptGS, a 3D scene editing framework that sculpts appearance edits into refined meshes, achieving improvements of 9.3\% in edited appearance quality and 28.0\% in mesh quality over the second-best methods.

    \item We design the MegaSculpt module with a spectral screening operator in normal-anchored deformation, decoupling high-frequency local deformation from low-frequency structural preservation to sculpt fine local details while stabilizing million-scale scene meshes.

    \item GEC is introduced to directly regulate Gaussian primitives via multi-view supervision reliability, suppressing cross-view supervision conflicts and providing dependable visual guidance for MegaSculpt to sculpt fine local details.
\end{itemize}

% Our contributions are summarized as follows:
% \begin{itemize}
%     \item We propose SculptGS, a two-stage framework that connects 2DGS editing with refined mesh geometry, enabling edited 3D scenes to be converted into explicit refined mesh outputs.
%     \item We introduce SV-GEC, a Gaussian-level edit consensus mechanism that mitigates unreliable multi-view supervision from 2D generative priors by gating primitive updates according to SAM3 derived target membership and surface-visible edit consistency.
%     \item We design MegaSculpt, a screened normal-anchored ARAP refinement method that converts visual normal priors into stable, localized mesh geometry refinement.
% \end{itemize}

\section{Related Work}

\subsection{3D Scene Editing}

3D scene editing \cite{zhuang2023dreameditor,zhuang2024tip} aims to modify a reconstructed scene according to user instructions while preserving its 3D structure and consistency across views. Instruct-NeRF2NeRF \cite{haque2023instruct} alternates instruction-guided image editing with NeRF optimization. ViCA-NeRF \cite{dong2023vica} improves consistency through depth-based correspondences and latent alignment, while ConsistDreamer \cite{chen2024consistdreamer} incorporates multi-view context and 3D-consistent noise into diffusion editing. MorphNeRF \cite{yu2024morphnerf} further introduces a learnable morphing network over generative NeRFs for controllable 3D geometry and texture editing, and Chen et al. \cite{chen2025revealing} decouple geometry and texture editing directions for text-guided 3D face manipulation. For Gaussian representations, Chen et al.'s GaussianEditor \cite{chen2024gaussianeditor} uses 2D diffusion guidance \cite{brooks2023instructpix2pix} to edit rendered views and optimize Gaussian parameters, while Wang et al.'s GaussianEditor \cite{wang2024gaussianeditor} restricts updates to text-localized Gaussian regions. Localized Gaussian Splatting Editing \cite{xiao2025localized} uses depth-guided inpainting and coarse-to-fine optimization for context-aware local edits, and RoMaP \cite{kim2025robust} combines geometry-aware part masks with regularized score distillation for part-level control. However, supervision from independently edited views can introduce inconsistent 3D updates. DGE \cite{chen2024dge} addresses this issue by making an image editor consistent across views with geometric cues, while EditSplat \cite{lee2025editsplat} introduces multi-view fusion guidance and attention-guided Gaussian optimization to reduce inconsistent updates. GaussCtrl \cite{wu2024gaussctrl} uses depth-conditioned diffusion \cite{zhang2023adding} and latent code alignment for multi-view editing, and CoreEditor \cite{zhu2026coreeditor} enforces correspondence-constrained attention during diffusion. VcEdit \cite{wang2024view}, InterGSEdit \cite{wen2025intergsedit}, and TrAME \cite{luo2025trame} use attention consistency, geometry priors, or trajectory anchoring to align edits across views. EditCast3D \cite{qu2025editcast3d}, VIP3DE \cite{chen2026fast}, and InstructMix2Mix \cite{gilo2026instructmix2mix} leverage video or multi-view generative priors \cite{blattmann2023stable,jiang2025vace} to produce more coherent edited observations, while Omni-3DEdit \cite{chen2026omni} and FluSplat \cite{huang2026flusplat} reduce optimization cost through one-pass or feed-forward editing. Beyond edited renderings, GSEdit \cite{palandra2024gsedit} extends Gaussian object editing to mesh extraction and texture refinement, while Edit2MeshGS \cite{fan2026edit2meshgs} improves mesh reconstruction through geometric constraints and semantic pruning. Nevertheless, extracting a coarse mesh from edited Gaussians alone cannot translate fine appearance details into explicit surface geometry, and iterative multi-view conflicts can further degrade appearance cues. In contrast, SculptGS directly regulates Gaussian primitives via GEC for consistent appearance editing and shifts fine geometric sculpting onto the reconstructed mesh.

\begin{figure*}[t]
    \centering
    \includegraphics[width=0.98\textwidth]{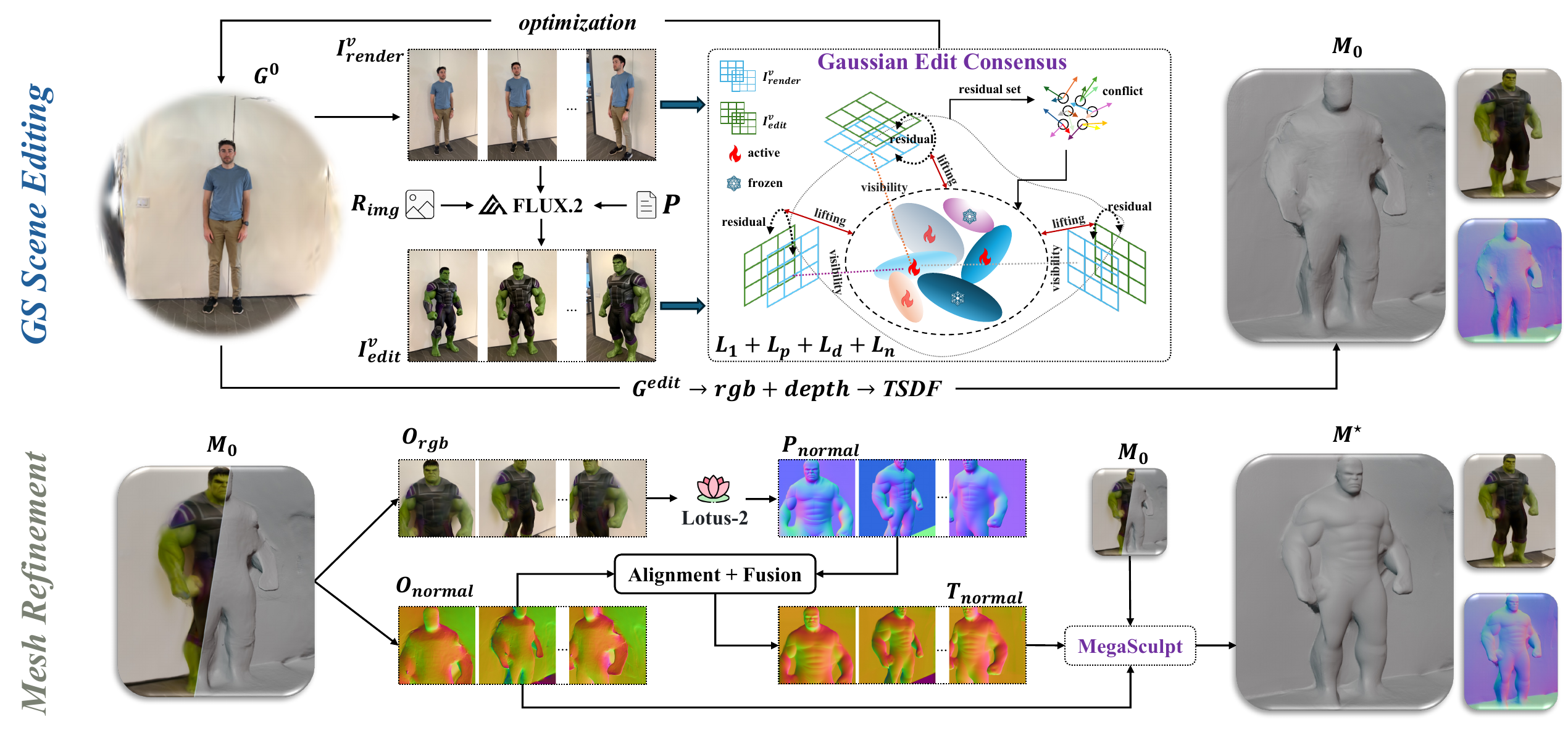}
    \caption{Overall pipeline of SculptGS. The 2DGS editing stage renders the reconstructed scene, uses FLUX.2 to generate edited views, and applies GEC during Gaussian optimization before TSDF mesh reconstruction. The mesh refinement stage renders the coarse mesh, fuses Lotus-2 normal priors, and uses MegaSculpt to produce geometry aligned with the edited appearance.}
    \label{fig:arg}
\end{figure*}

\subsection{Mesh Editing}

Mesh editing is commonly formulated as a geometric deformation problem. Classical methods such as Laplacian editing \cite{sorkine2004laplacian}, biharmonic deformation \cite{jacobson2011bounded}, and ARAP \cite{sorkine2007rigid} propagate user constraints through differential coordinates, smooth interpolation, or local rigidity energies. These solvers provide stable geometric regularization, but they usually rely on explicit handles or anchors and do not infer missing geometry from edited appearance. Recent methods have introduced visual or generative priors into mesh deformation. TextDeformer \cite{gao2023textdeformer} optimizes triangle Jacobians with differentiable rendering and CLIP \cite{radford2021learning} or DINO \cite{oquab2023dinov2} guidance, while APAP \cite{yoo2024plausible} combines Jacobian based deformation, differentiable Poisson reconstruction, and diffusion priors to improve edit plausibility. These methods show that 2D priors can guide mesh deformation, but they mainly edit a given mesh under text, image, or handle based objectives. Closer to our refinement stage, Geometry in Style \cite{dinh2025geometry} converts target normals into mesh stylization with differentiable ARAP, and Implicit ARAP \cite{baieri2024implicit} extends handle guided ARAP to high resolution meshes and neural fields. These unscreened or handle-dependent solvers are tailored to clean, small-scale meshes and suffer from low-frequency drift or prohibitive memory overhead on noisy, multi-component scene meshes. In contrast, MegaSculpt introduces a spectral screening operator into normal-anchored deformation to sculpt fine local details from the edited appearance while stabilizing million-scale scene meshes.

\section{Method}

\subsection{Overall Pipeline}

Given an initial reconstructed 2D Gaussian Splatting (2DGS) \cite{huang20242d} scene $\mathcal{G}^{0}$, calibrated camera views $\mathcal{V}$, an editing instruction $P$, and an optional reference image $R_{\mathrm{img}}$, SculptGS produces a refined mesh whose geometry is better aligned with the edited scene appearance. As shown in Fig.~\ref{fig:arg}, the framework contains two stages: 2DGS editing and mesh refinement.

Following 2DGS, each primitive is represented as an oriented planar Gaussian:
\begin{equation}
\mathbf{X}_i(u,v)
=
\mathbf{p}_i+s_i^u\mathbf{t}_i^u u+s_i^v\mathbf{t}_i^v v,
\end{equation}
where $\mathbf{p}_i$ is the Gaussian center, $\mathbf{t}_i^u,\mathbf{t}_i^v$ are tangent directions, and $s_i^u,s_i^v$ are planar scales. During 2DGS editing, SculptGS renders $I_{\mathrm{render}}^v$ from each selected view $v\in\mathcal{V}$ and applies FLUX.2 \cite{flux-2-2025} to generate edited supervision:
\begin{equation}
I_{\mathrm{edit}}^{v}
=
\Phi_{\mathrm{FLUX}}
\left(
I_{\mathrm{render}}^{v}, P, R_{\mathrm{img}}
\right),
\end{equation}
where $\Phi_{\mathrm{FLUX}}$ denotes the FLUX.2 editor. The edited views supervise the 2DGS optimization through an image-guided objective with geometry-aware regularization:
\begin{equation}
\mathcal{L}_{\mathrm{edit}}
=
\lambda_{1}\mathcal{L}_{1}
+\lambda_{p}\mathcal{L}_{p}
+\lambda_{d}\mathcal{L}_{d}
+\lambda_{n}\mathcal{L}_{n},
\end{equation}
where $\mathcal{L}_{1}$ and $\mathcal{L}_{p}$ are reconstruction and perceptual losses between rendered and edited views, and $\mathcal{L}_{d}$ and $\mathcal{L}_{n}$ are the 2DGS depth distortion and normal consistency regularizers. During this optimization, GEC estimates Gaussian-level reliability and modulates updates according to target membership and surface-visible edit consistency. After 2DGS editing, SculptGS reconstructs a coarse mesh $M_0=(V_0,F)$ directly from the edited 2DGS scene $\mathcal{G}^{\mathrm{edit}}$ by fusing rendered depth maps with TSDF.

During mesh refinement, SculptGS renders multi-view RGB images of $M_0$ and uses a visual normal prediction model to estimate appearance-derived normal priors. The predictions are aligned to the mesh coordinate convention and fused onto mesh vertices, producing the target field $U^\star=\{u_i^\star\}_{i=1}^{N}$. Given $U^\star$, MegaSculpt refines $M_0$ through a screened normal-anchored ARAP formulation, converting visual normal cues into localized vertex displacement while preserving topology and large-scale shape. The final output is a refined mesh $M^\star=(V^\star,F)$.

\subsection{Gaussian Edit Consensus}

FLUX.2 edited views provide strong image-level supervision, but different views may still induce inconsistent updates for the same Gaussian. GEC addresses this by estimating how reliable the multi-view edit evidence is at the Gaussian level before applying gradients. For each view $v$, let $\mathbf{r}_v(\mathbf{x})=I_{\mathrm{edit}}^v(\mathbf{x})-I_{\mathrm{render}}^v(\mathbf{x})$ be the image-space edit residual at pixel $\mathbf{x}$. We treat this residual as view-level edit evidence rather than a direct geometric displacement. GEC lifts the residual evidence to a surface-visible Gaussian $g_i$ using its rendering contribution $w_{i,v}(\mathbf{x})$. With $Z_i^v=\sum_{\mathbf{x}}w_{i,v}(\mathbf{x})+\varepsilon$, the view-level edit evidence is:
\begin{equation}
\begin{aligned}
\mathbf{e}_i^v
&=
\frac{1}{Z_i^v}
\sum_{\mathbf{x}}
w_{i,v}(\mathbf{x})\mathbf{r}_v(\mathbf{x}),
\end{aligned}
\end{equation}
where $\mathbf{e}_i^v$ denotes the residual-weighted edit evidence observed for Gaussian $g_i$ in view $v$.

GEC separates target membership from residual magnitude. We first segment target regions in rendered views with SAM3 \cite{carion2025sam} and then use the semantic tracking strategy of GaussianEditor \cite{chen2024gaussianeditor} to lift the multi-view 2D masks to Gaussian primitives, obtaining a binary Gaussian target mask $m_i^{\mathit{target}}\in\{0,1\}$ over the edit set $\mathcal{M}_{\mathrm{tar}}$. The $\mathit{target}$ factor is defined as
\begin{equation}
\mathit{target}_i
=
m_i^{\mathit{target}}
=
\begin{cases}
1, & g_i\in\mathcal{M}_{\mathrm{tar}},\\
0, & g_i\notin\mathcal{M}_{\mathrm{tar}}.
\end{cases}
\end{equation}
Thus, the $\mathit{target}$ factor specifies whether a Gaussian belongs to the semantic edit region, while the residual evidence is only used to estimate multi-view edit consistency.

For each Gaussian, GEC aggregates proposals only from its visible view set $\mathcal{V}_i$. With $K_i=|\mathcal{V}_i|$ and $\bar{K}_i=\max(K_i,1)$, we compute the consensus evidence $\mathbf{e}_i=\bar{K}_i^{-1}\sum_{v\in\mathcal{V}_i}\mathbf{e}_i^v$ and the cross-view variance $\sigma_i^2=(3\bar{K}_i)^{-1}\sum_{v\in\mathcal{V}_i}\|\mathbf{e}_i^v-\mathbf{e}_i\|_2^2$. The $\mathit{conflict}$ score is then defined as
\begin{equation}
\mathit{conflict}_i
=
\operatorname{clamp}
\left(
\frac{\sqrt{\sigma_i^2}}{\sigma_{\mathit{conflict}}},
0,1
\right).
\end{equation}
The consensus vector $\mathbf{e}_i$ summarizes the Gaussian-level edit evidence, and $\mathit{conflict}_i$ increases when different views provide incompatible evidence. The scale $\sigma_{\mathit{conflict}}$ controls how much proposal variance is treated as a strong cross-view conflict.

GEC converts the estimated edit state into a reliability gate:
\begin{equation}
\begin{aligned}
\eta_i
&=
\operatorname{clamp}
\Big(
\mathit{target}_i
\cdot
\mathit{visibility}_i
\\
&\qquad\quad
\cdot
(1-\mathit{conflict}_i),
\eta_{\min},
\eta_{\max}
\Big),
\end{aligned}
\end{equation}
where $\mathit{target}_i$ indicates whether $g_i$ belongs to the SAM3 derived Gaussian target mask, $\mathit{visibility}_i=\operatorname{clamp}(K_i/K_{\min},0,1)$ downweights Gaussians observed from too few views, and $(1-\mathit{conflict}_i)$ suppresses inconsistent multi-view supervision. We use $\eta_{\min}=0$ by default, so non-target Gaussians receive zero GEC weight.

\begin{figure}[t]
    \centering
    \includegraphics[width=0.98\columnwidth]{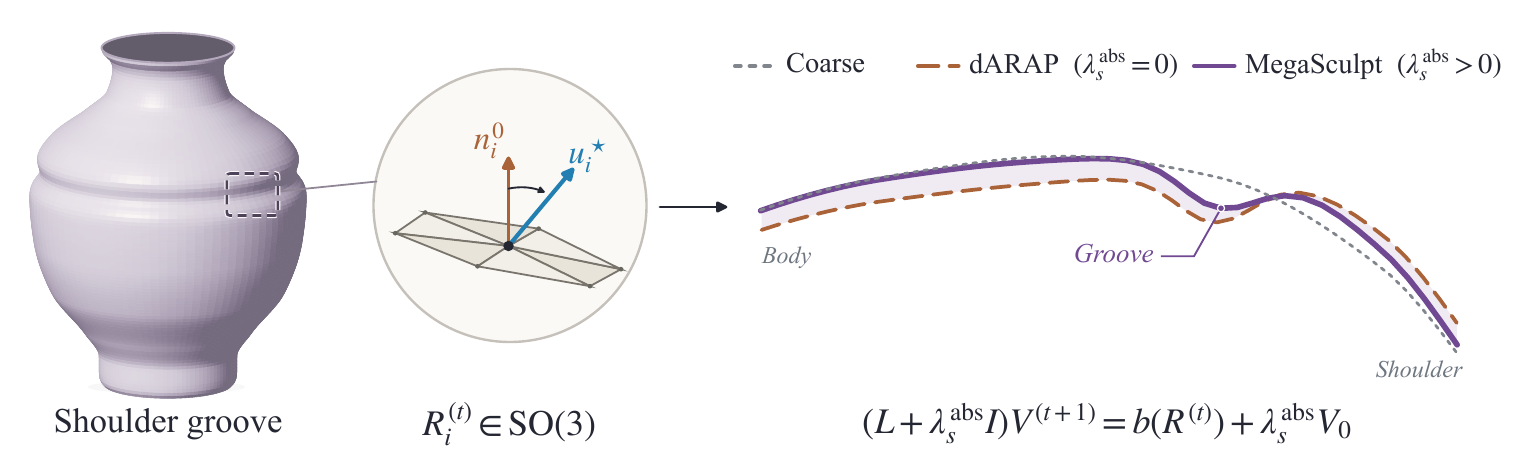}
    \caption{Mechanism of MegaSculpt on a local shoulder groove. The local step computes per-vertex rotations $R_i^{(t)}\in\mathrm{SO}(3)$ aligning coarse normals $n_i^0$ with target normals $u_i^\star$ (middle). In the global solve (right), unlike unscreened dARAP ($\lambda_s^{\mathrm{abs}}=0$) that introduces global low-frequency drift, MegaSculpt ($\lambda_s^{\mathrm{abs}}>0$) sculpts the local groove while anchoring the overall shape to the coarse mesh.}
    \label{fig:mega}
\end{figure}

The reliability gate directly scales the per-Gaussian gradient:
\begin{equation}
\widetilde{\nabla}_{\theta_i}
\mathcal{L}_{\mathrm{edit}}
=
\eta_i
\nabla_{\theta_i}
\mathcal{L}_{\mathrm{edit}} ,
\end{equation}
where $\theta_i$ denotes the learnable parameters of $g_i$. In practice, the same gate is applied to the per-Gaussian gradient and its Adam optimizer states, with states cleared for zero-gated Gaussians to prevent residual momentum updates. Thus, GEC acts as a Gaussian-level reliability weight that restricts updates to the target region and weakens unstable or poorly observed edit evidence.

\begin{table*}[t]
    \caption{Quantitative comparison of 3D scene editing methods across 20 editing tasks. $^{*}$ denotes replacing the original 2D editor with FLUX.2; Ours$^{\prime}$ denotes our Stage-1 output (coarse mesh without MegaSculpt); and DA3 denotes Stage-1 depth supervision using Depth Anything 3. Stage-2 mesh refinement preserves Stage-1 editing metrics. $\uparrow$/$\downarrow$ indicate higher/lower is better, with \textbf{bold} and \underline{underlined} highlighting the best and second-best results, respectively.}
    \label{tab:scene-editing}
    \centering
    \footnotesize
    \setlength{\tabcolsep}{2pt}
    \renewcommand{\arraystretch}{1.14}
    \begin{tabular*}{\textwidth}{@{\extracolsep{\fill}}l*{10}{c}@{}}
        \toprule
        \multirow{2}{*}{Method} & \multirow{2}{*}{Pub.} & \multirow{2}{*}{Representation}
            & \multicolumn{3}{c}{Editing metrics}
            & \multicolumn{3}{c}{Mesh metrics}
            & \multicolumn{2}{c}{Editing efficiency} \\
        \cmidrule(lr){4-6}\cmidrule(lr){7-9}\cmidrule(l){10-11}
        & & & $\mathrm{CDS}\uparrow$ & $\mathrm{CS}\uparrow$ & $\mathrm{3DC}\uparrow$
          & $\mathrm{SCAR}\downarrow$ & $\mathrm{NV}\downarrow$ & $\mathrm{BER}\downarrow$
          & $\mathrm{Time}\downarrow$ & $\mathrm{Mem.}\downarrow$ \\
        \midrule
        GaussianEditor~\cite{chen2024gaussianeditor} & \multirow{2}{*}{CVPR 2024} & 3DGS & 0.1216 & 0.2469 & 51.49 & 0.0089 & 50.43 & 0.0721 & $\sim$20\,min & \textbf{$\sim$16\,GB} \\
        GaussianEditor$^{*}$ &  & 3DGS & 0.1450 & \underline{0.2521} & 58.46 & 0.0071 & 49.90 & 0.0760 & $\sim$23\,min & $\sim$37\,GB\\
        VcEdit~\cite{wang2024view} & ECCV 2024 & 3DGS & 0.1054 & 0.2378 & 56.40 & 0.0095 & 51.28 & 0.0887 & $\sim$32\,min & $\sim$28\,GB \\
        DGE~\cite{chen2024dge} & ECCV 2024 & 3DGS & 0.1207 & 0.2378 & 53.05 & 0.0077 & 50.60 & 0.0786 & \textbf{$\sim$6\,min} & \underline{$\sim$20\,GB} \\
        EditSplat~\cite{lee2025editsplat} & \multirow{2}{*}{CVPR 2025} & 3DGS & 0.1369 & 0.2392 & 58.76 & 0.0082 & 50.54 & 0.0973 & \underline{$\sim$8\,min} & $\sim$21\,GB\\
        EditSplat$^{*}$ &  & 3DGS & 0.1380 & 0.2442 & 55.14 & 0.0087 & 50.81 & 0.0993 & $\sim$12\,min & $\sim$40\,GB \\
        VIP3DE~\cite{chen2026fast} & AAAI 2026 & 3DGS & 0.0071 & 0.2006 & 55.51 & 0.0093 & 51.04 & 0.0883 & $\sim$15\,min & $\sim$59\,GB \\
        \midrule
        \multicolumn{11}{@{}>{\columncolor[gray]{0.90}[0pt][0pt]}l@{}}{\hspace{2pt}\textit{Single-stage editing}} \\
        Edit2MeshGS~\cite{fan2026edit2meshgs} & arXiv 2026 & 2DGS & 0.1813 & 0.2505 & \underline{74.91} & \underline{0.0024} & 37.94 & 0.0223 & $\sim$10\,min & $\sim$38\,GB \\
        Ours$^{\prime}$ & -- & 2DGS & 0.1982 & 0.2633 & 76.93 & 0.0039 & \underline{37.75} & \underline{0.0210} & $\sim$10\,min & $\sim$38\,GB \\
        Ours$^{\prime}$ + DA3~\cite{lin2025depth} & -- & 2DGS & \underline{0.1837} & 0.2360 & 70.18 & 0.0041 & 38.98 & 0.0239 & $\sim$12\,min & $\sim$40\,GB \\
        \midrule
        \multicolumn{11}{@{}>{\columncolor[gray]{0.90}[0pt][0pt]}l@{}}{\hspace{2pt}\textit{Two-stage editing}} \\
        Ours$^{\prime}$ + Geometry in Style~\cite{dinh2025geometry} & -- & 2DGS & \multirow{2}{*}{\textbf{0.1982}} & \multirow{2}{*}{\textbf{0.2633}} & \multirow{2}{*}{\textbf{76.93}} & 0.0032 & 38.97 & 0.0218 & $\sim$30\,min & $\sim$38\,GB \\
        \textbf{Ours} & -- & 2DGS &  &  &  & \textbf{0.0019} & \textbf{35.67} & \textbf{0.0157} & $\sim$15\,min & $\sim$38\,GB \\
        \bottomrule
    \end{tabular*}
    \smallskip
\end{table*}

\begin{figure*}[t]
    \centering
    \includegraphics[width=0.98\textwidth]{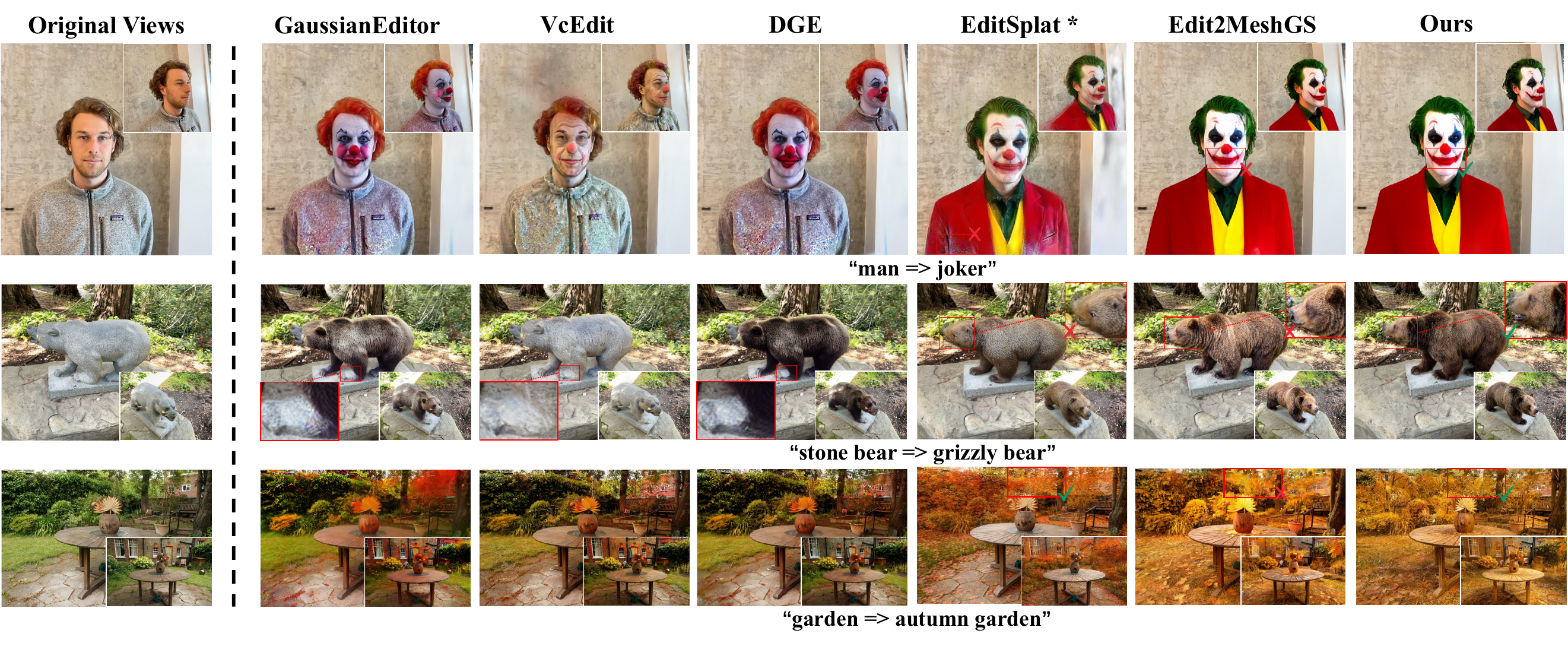}
    \caption{Qualitative comparison of edited renderings among Gaussian-based 3D scene editing methods. Each example displays two viewpoints to evaluate multi-view consistency, with red boxes and magnified insets highlighting local details (red crosses indicate artifacts or blur, and green checkmarks indicate clean, faithful edits). EditSplat$^{*}$ denotes the FLUX.2-adapted variant. SculptGS produces finer local details and stronger multi-view consistency than competing methods.}
    \label{fig:comp}
\end{figure*}

\subsection{MegaSculpt}

The coarse mesh $M_0=(V_0,F)$ reconstructed after 2DGS editing may retain pre-edit surface layout or residual source geometry, causing a mismatch between plausible edited appearance and explicit surface geometry. MegaSculpt bridges this gap by first constructing a confidence-weighted target normal field $U^\star=\{u_i^\star\}_{i=1}^{N}$ from multi-view visual normal predictions and then translating these orientation priors into localized vertex displacements while preserving topology and overall shape. Compared with the unscreened dARAP system $LV=b(R)$ \cite{dinh2025geometry}, which does not directly penalize displacement from the reference mesh, MegaSculpt introduces a distributed screened anchor that suppresses broad low-frequency drift while retaining local geometric responses (Fig.~\ref{fig:mega}).

\noindent\textbf{Multi-View Visual Normal Alignment and Fusion.}
For each calibrated view $v\in\mathcal{V}$, SculptGS rasterizes $M_0$ to obtain RGB renderings, coarse world-space normals $n_v^0(\mathbf{x})$, foreground masks $\Omega_v$, and per-pixel barycentric hit information, and predicts camera-space normals $\widehat{n}_v^{\mathrm{cam}}(\mathbf{x})$ with Lotus-2 \cite{he2025lotus}. To match the 3D scene convention, we select the signed-axis matrix $S_v^\star\in\mathcal{S}$ maximizing agreement with $n_v^0(\mathbf{x})$:
\begin{equation}
\begin{aligned}
S_v^\star
&=
\arg\max_{S\in\mathcal{S}}
\frac{1}{|\Omega_v|}
\sum_{\mathbf{x}\in\Omega_v}
\left\langle
n_v^0(\mathbf{x}),
R_v^\top S\widehat{n}_v^{\mathrm{cam}}(\mathbf{x})
\right\rangle ,
\\
\widetilde{n}_v^{\mathrm{w}}(\mathbf{x})
&=
\operatorname{normalize}\!\left(R_v^\top S_v^\star\widehat{n}_v^{\mathrm{cam}}(\mathbf{x})\right),
\end{aligned}
\end{equation}
where $R_v$ is the world-to-camera rotation. Valid pixel observations are then barycentrically projected onto incident vertices, filtered via angular median outlier rejection to form a retained set $\mathcal{O}_i$, and fused into confidence-weighted target normals:
\begin{equation}
\begin{aligned}
\widehat{u}_i
&=
\operatorname{normalize}\!\left(\sum_{o\in\mathcal{O}_i} q_{io}\widetilde{n}_o^{\mathrm{w}}\right),
\\
u_i^\star
&=
\operatorname{normalize}\!\left(n_i^0+\beta a_i(\widehat{u}_i-n_i^0)\right),
\end{aligned}
\end{equation}
where $q_{io}$ is the barycentric projection weight, $n_i^0$ is the unit vertex normal of $M_0$ at $v_i^0$, $\beta$ controls the prior strength, and $a_i\in[0,1]$ aggregates view support $|\mathcal{O}_i|$, angular dispersion, and occlusion validity so that low-confidence vertices remain anchored near $n_i^0$.

\noindent\textbf{Local Normal-Anchored Rotation.}
MegaSculpt follows a local--global ARAP solver that injects $U^\star$ into an edge-based deformation field. Let $E$ be the edge set induced by $F$, $V^{(t)}=\{v_i^{(t)}\}_{i=1}^{N}$ be the vertices at iteration $t$, $\mathcal{N}(i)$ be the one-ring neighbors of vertex $i$, $e_{ij}^0=v_i^0-v_j^0$, and $e_{ij}^{(t)}=v_i^{(t)}-v_j^{(t)}$. The local step solves a normal-anchored Procrustes problem for each vertex:
\begin{equation}
\begin{aligned}
R_i^{(t)}
&=
\arg\min_{R\in\mathrm{SO}(3)}
\Big[
\sum_{j\in\mathcal{N}(i)}
w_{ij}
\left\|
R e_{ij}^{0}
-
e_{ij}^{(t)}
\right\|_2^2
\\
&\quad\qquad
+
\lambda_{\mathrm{nl}} m_i
\left\|
R n_i^0
-
u_i^\star
\right\|_2^2
\Big],
\end{aligned}
\end{equation}
where $w_{ij}$ is the non-negative cotangent edge weight, $m_i$ is a vertex area weight, and $\lambda_{\mathrm{nl}}$ controls the target normal strength. The edge term preserves local geometric coherence, while the normal term turns appearance-derived surface orientation into a rotation signal rather than a direct and noisy vertex displacement. Expanding the squared terms yields a weighted orthogonal Procrustes problem with closed-form solution via the local covariance $C_i^{(t)}$ and its singular value decomposition $C_i^{(t)}=U_i\Sigma_i V_i^\top$:
\begin{equation}
\begin{aligned}
C_i^{(t)}
&=
\sum_{j\in\mathcal{N}(i)}
w_{ij} e_{ij}^{(t)}(e_{ij}^{0})^\top
+
\lambda_{\mathrm{nl}} m_i u_i^\star (n_i^0)^\top ,
\\
R_i^{(t)}
&=
U_i
\operatorname{diag}\!\left(1,1,\det(U_i V_i^\top)\right)
V_i^\top .
\end{aligned}
\end{equation}
Because each $R_i^{(t)}$ depends only on sparse one-ring edge neighborhoods, this closed-form step is computed independently across vertices without dense pairwise buffers.

\noindent\textbf{Screened Global ARAP and Million-Scale Realization.}
Given the rotations, MegaSculpt updates vertex positions by minimizing a screened ARAP objective. To make the anchor strength comparable across mesh resolutions, the dimensionless user weight $\lambda_s$ is normalized as $\lambda_s^{\mathrm{abs}}=\lambda_s\operatorname{median}(\operatorname{diag}(L))$, where $L$ is the cotangent Laplacian:
\begin{equation}
\begin{aligned}
V^{(t+1)}
&=
\arg\min_V
\Big[
\sum_{(i,j)\in E}
w_{ij}
\|
(v_i-v_j)
-
\tfrac{1}{2}
(R_i^{(t)}+R_j^{(t)})
\\
&\qquad\qquad
(v_i^0-v_j^0)
\|_2^2
+
\lambda_s^{\mathrm{abs}}
\sum_i
\|
v_i-v_i^0
\|_2^2
\Big].
\end{aligned}
\end{equation}
Setting the gradient to zero yields the sparse screened linear system
\begin{equation}
\begin{aligned}
(L+\lambda_s^{\mathrm{abs}}I)V^{(t+1)}
&=
b(R^{(t)})+\lambda_s^{\mathrm{abs}}V_0 ,
\\
b_i(R^{(t)})
&=
\sum_{j\in\mathcal{N}(i)}
\frac{w_{ij}}{2}(R_i^{(t)}+R_j^{(t)})(v_i^0-v_j^0),
\end{aligned}
\end{equation}
where the diagonal screening term provides a distributed soft anchor to $M_0$ without introducing dense vertex-to-vertex coupling.

For million-scale meshes, this screened formulation admits a clear spectral interpretation. When $L\phi_k=\mu_k\phi_k$, the spectral screening operator shifts the spectrum as
\begin{equation}
\left(
L+\lambda_s^{\mathrm{abs}} I
\right)\phi_k
=
\left(
\mu_k+\lambda_s^{\mathrm{abs}}
\right)\phi_k ,
\end{equation}
lifting near-zero eigenmodes by $\lambda_s^{\mathrm{abs}}$ to improve conditioning and suppress excessive low-frequency deformation without freezing local detail sculpting. Furthermore, because TSDF reconstructions of real scenes often contain multiple disconnected components, MegaSculpt partitions $M_0$ into connected components $\{M_0^c\}$ and solves each component independently:
\begin{equation}
\left(
L^c+\lambda_s^{\mathrm{abs}} I^c
\right)V^{c,(t+1)}
=
b^c(R^{(t)})+\lambda_s^{\mathrm{abs}} V_0^c ,
\end{equation}
where $L^c$ and $I^c$ are the component Laplacian and identity matrix. The positive screening term automatically removes the component-wise translation null space without manual handle constraints, while independent component solves substantially lower peak memory on million-scale meshes. Alternating the local and global steps for $T_m$ iterations produces $V^\star$, yielding the refined mesh $M^\star=(V^\star,F)$ whose geometry aligns with the edited appearance.

\begin{figure*}[!t]
    \centering
    \includegraphics[width=0.98\textwidth]{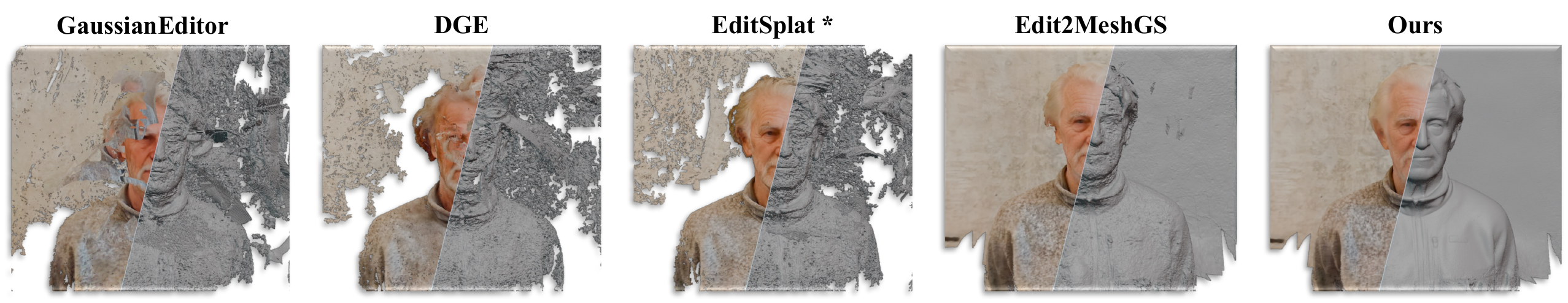}
    \caption{Qualitative comparison of reconstructed meshes from different 3D scene editing methods. Each split view pairs colored appearance (left) with untextured mesh geometry (right), where EditSplat$^{*}$ uses FLUX.2. Compared with the fragmented surfaces of 3DGS baselines and noisy geometry of Edit2MeshGS, SculptGS yields cleaner surfaces and finer local details.}
    \label{fig:scene-mesh-comp}
\end{figure*}

\begin{figure*}[t]
    \centering
    \includegraphics[width=0.98\textwidth]{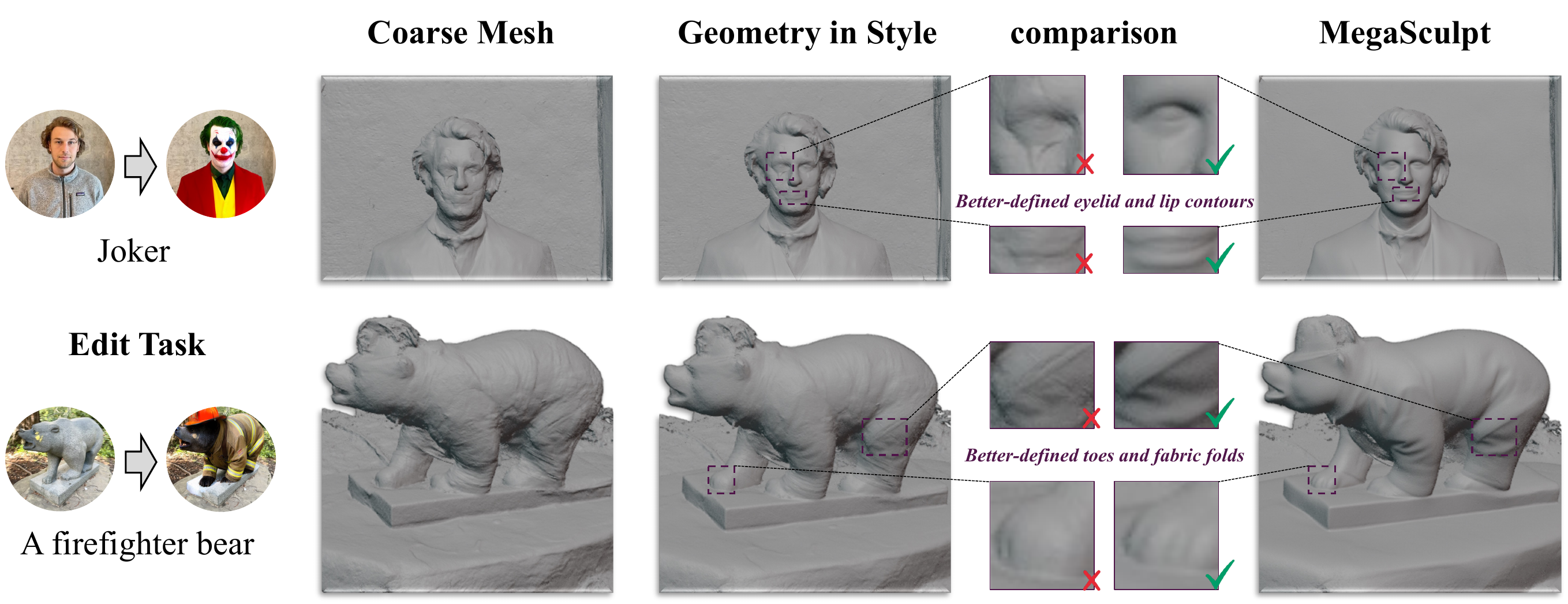}
    \caption{Qualitative comparison of Stage-2 mesh refinement against the coarse mesh and Geometry in Style. Magnified insets compare Geometry in Style (red crosses) with MegaSculpt (green checkmarks), demonstrating that MegaSculpt sculpts finer local geometric details while preserving the overall structure.}
    \label{fig:mesh-comp}
\end{figure*}

% \begin{table}[t]
%     \caption{User preference (\%) for rendering quality.}
%     \label{tab:user-study-rendering}
%     \centering
%     \footnotesize
%     \setlength{\tabcolsep}{2pt}
%     \renewcommand{\arraystretch}{1.08}
%     \begin{tabular*}{\columnwidth}{@{\extracolsep{\fill}}lcc@{}}
%         \toprule
%         Method & Fidelity & View consistency \\
%         \midrule
%         GaussianEditor$^{*}$ & 3.33 & 3.33 \\
%         EditSplat$^{*}$ & 13.33 & 28.33 \\
%         Edit2MeshGS & 38.33 & 16.67 \\
%         Ours & 45.00 & 51.67 \\
%         \bottomrule
%     \end{tabular*}
% \end{table}

% \begin{table}[t]
%     \caption{User preference (\%) for mesh quality.}
%     \label{tab:user-study-mesh}
%     \centering
%     \footnotesize
%     \setlength{\tabcolsep}{2pt}
%     \renewcommand{\arraystretch}{1.08}
%     \begin{tabular*}{\columnwidth}{@{\extracolsep{\fill}}lcc@{}}
%         \toprule
%         Method & Quality & Alignment \\
%         \midrule
%         EditSplat$^{*}$ & 5.00 & 6.67 \\
%         Edit2MeshGS & 33.33 & 21.67 \\
%         Ours$^{\prime}$ & 15.00 & 11.67 \\
%         Ours$^{\prime}$ + Geometry in Style & 10.00 & 18.33 \\
%         Ours & 36.67 & 41.67 \\
%         \bottomrule
%     \end{tabular*}
% \end{table}

\section{Experiments}

\subsection{Experimental Setup}

\noindent\textbf{Datasets.}
We evaluate SculptGS on scenes selected from LLFF \cite{mildenhall2019local}, Instruct-NeRF2NeRF \cite{haque2023instruct}, Mip-NeRF 360 \cite{barron2022mip}, and DreamEditor \cite{zhuang2023dreameditor}. The selected data cover diverse editing targets, including indoor and outdoor scenes, human subjects, and object-centric captures. We construct 20 editing tasks from these scenes for all experiments.

\noindent\textbf{Metrics.}
Following prior 3D editing works \cite{chen2024dge,lee2025editsplat}, we evaluate edited Gaussian renderings using CLIP Directional Similarity (CDS) and CLIP Similarity (CS), which measure editing direction alignment and target semantic consistency, respectively. Following GroupEditing \cite{ma2026group}, we additionally adopt 3D Consistency (3DC) to evaluate multi-view editing consistency across rendered views. For reconstructed mesh quality, we report Small Component Area Ratio (SCAR), Normal Variation (NV), and Boundary Edge Ratio (BER), which measure floating fragments and residual geometry, local surface roughness, and holes or open boundaries, respectively; lower values indicate cleaner, smoother, and more continuous meshes. To further evaluate geometric alignment during mesh refinement, we report the Mean, P50, and P90 angular errors ($^\circ$) between rendered mesh normals and target visual normal priors over valid pixels, capturing average, median, and high-percentile discrepancies. We also measure editing efficiency via runtime and peak GPU memory, and conduct a user study with 60 participants assessing rendering quality and mesh quality.

\noindent\textbf{Comparison Methods.}
For 3D scene editing, we compare SculptGS against GaussianEditor \cite{chen2024gaussianeditor}, VcEdit \cite{wang2024view}, DGE \cite{chen2024dge}, EditSplat \cite{lee2025editsplat}, VIP3DE \cite{chen2026fast}, and Edit2MeshGS \cite{fan2026edit2meshgs}. For a fair comparison under the same 2D editing prior, we further evaluate GaussianEditor$^{*}$ and EditSplat$^{*}$, which replace their original editors with FLUX.2-klein-9B \cite{flux-2-2025}, matching Edit2MeshGS and our method. We denote our Stage-1 edited 2DGS scene and its TSDF coarse mesh as Ours$^{\prime}$. To compare alternative single-stage geometric constraints, Ours$^{\prime}$ + DA3 \cite{lin2025depth} extracts depth priors from the edited views using Depth Anything 3 and uses them to regulate $\mathcal{L}_d$, aligning the rendered scene depth with the predicted depth priors during editing. For Stage-2 mesh refinement, we compare MegaSculpt with Geometry in Style \cite{dinh2025geometry} applied to the same coarse mesh and target normal priors (Ours$^{\prime}$ + Geometry in Style).

\begin{figure}[t]
    \centering
    \includegraphics[width=0.98\columnwidth]{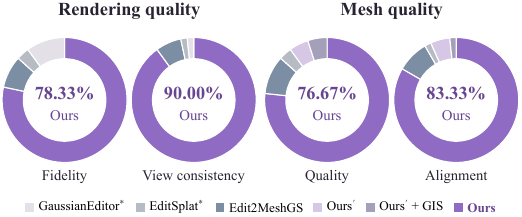}
    \caption{User preference (\%) for rendering quality and mesh quality across four evaluation criteria. GIS denotes Geometry in Style, and center values indicate the preference share of SculptGS, which achieves the highest preference on every criterion.}
    \label{fig:user-study}
\end{figure}

\begin{figure}[t]
    \centering
    \includegraphics[width=1\columnwidth]{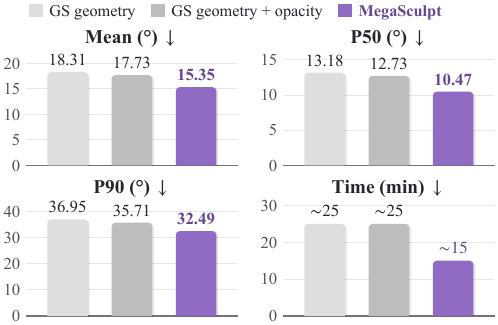}
    \caption{Quantitative comparison between pre-extraction Gaussian-stage refinement and post-extraction refinement with MegaSculpt across 20 editing tasks in normal angular error ($^\circ$) and runtime. Lower is better ($\downarrow$); MegaSculpt achieves lower Mean, P50, and P90 errors in substantially less time.}
    \label{fig:gs-vs-mesh}
\end{figure}

To further compare refining geometry \emph{before} versus \emph{after} mesh extraction, we construct two Gaussian-stage refinement baselines that inject the same fixed Lotus-2 normal priors $\hat{\mathbf{n}}_L$ directly into the edited 2DGS scene prior to TSDF extraction. Specifically, they augment the normal consistency objective $\mathcal{L}_n$ with dual cosine-distance losses aligning both the rendered Gaussian normal $\hat{\mathbf{n}}_r$ and the depth-derived surface normal $\hat{\mathbf{n}}_D$ to $\hat{\mathbf{n}}_L$ over the foreground region $\Omega$:
\begin{equation}
\begin{aligned}
\mathcal{L}_{\mathrm{prior}}
&=
\frac{1}{2|\Omega|}\sum_{\mathbf{x}\in\Omega}
\Big[(1-\hat{\mathbf{n}}_r^\top\hat{\mathbf{n}}_L)
+(1-\hat{\mathbf{n}}_D^\top\hat{\mathbf{n}}_L)\Big],
\\
\mathcal{L}_{\mathrm{gs}}
&=
\mathcal{L}_{\mathrm{prior}}
+\gamma_n\mathcal{L}_n
+\gamma_d\mathcal{L}_d
+\gamma_{\mathrm{rgb}}\mathcal{L}_{\mathrm{RGB}}
+\gamma_\alpha\mathcal{L}_\alpha ,
\end{aligned}
\end{equation}
where $\mathcal{L}_{\mathrm{RGB}}$ and $\mathcal{L}_\alpha$ preserve the edited RGB appearance and accumulated opacity, respectively. Under fixed color parameters, \emph{GS geometry} optimizes only Gaussian positions, scales, and rotations, whereas \emph{GS geometry + opacity} additionally optimizes per-Gaussian opacity before re-extracting the mesh.

\noindent\textbf{Implementation Details.}
For 2DGS editing, we sample 20 calibrated training views per scene and use FLUX.2-klein-9B as the 2D editor. Coarse meshes are extracted by fusing rendered depth maps with TSDF in Open3D (voxel size $0.004$, truncation threshold $0.02$), applied uniformly across all compared methods for fair mesh evaluation. For MegaSculpt, we set $T_m=5$, $\lambda_{\mathrm{nl}}=12$, $\lambda_s=10^{-4}$, and $\beta=1$ by default. All experiments are conducted on a single NVIDIA L20 GPU with 48\,GB memory.

\begin{table}[t]
    \caption{Normal angular error ($^\circ$) between rendered mesh normals and target visual normal priors over valid pixels across 20 tasks. Lower is better ($\downarrow$), with \textbf{bold} indicating the best results and the shaded row denoting our method.}
    \label{tab:normal-error}
    \centering
    \footnotesize
    \setlength{\tabcolsep}{2pt}
    \renewcommand{\arraystretch}{1.08}
    \begin{tabularx}{\columnwidth}{l*{3}{>{\centering\arraybackslash}X}}
        \toprule
        Method & $\mathrm{Mean}\downarrow$ & $\mathrm{P50}\downarrow$ & $\mathrm{P90}\downarrow$ \\
        \midrule
        Ours$^{\prime}$ & 18.90 & 14.07 & 39.33 \\
        Ours$^{\prime}$ + Geometry in Style & 25.91 & 18.15 & 58.89 \\
        \rowcolor[gray]{0.90}
        Ours & \textbf{15.35} & \textbf{10.47} & \textbf{32.49} \\
        \bottomrule
    \end{tabularx}
\end{table}

\begin{table}[!t]
    \caption{Ablation of the 2D editing prior and GEC components on 2DGS. IP2P denotes InstructPix2Pix, and $\checkmark$/$\times$ indicate enabled/disabled factors.}
    \label{tab:sv-gec-ablation}
    \centering
    \footnotesize
    \setlength{\tabcolsep}{2pt}
    \renewcommand{\arraystretch}{1.08}
    \begin{tabularx}{\columnwidth}{l*{5}{>{\centering\arraybackslash}X}}
        \toprule
        \multirow{2}{*}{Editing prior} & \multicolumn{3}{c}{GEC} & \multirow{2}{*}{$\mathrm{CDS}\uparrow$} & \multirow{2}{*}{$\mathrm{CS}\uparrow$} \\
        \cmidrule(lr){2-4}
        & $\mathit{target}$ & $\mathit{visibility}$ & $\mathit{conflict}$ & & \\
        \midrule
        IP2P   & $\times$ & $\times$ & $\times$ & 0.1403 & 0.2545 \\
        IP2P   & $\checkmark$ & $\checkmark$ & $\checkmark$ & 0.1582 & 0.2586\\
        \midrule
        FLUX.2 & $\times$ & $\times$ & $\times$ & 0.1887 & 0.2431 \\
        FLUX.2 & $\times$ & $\checkmark$ & $\checkmark$ & 0.1850 & 0.2574 \\
        FLUX.2 & $\checkmark$ & $\times$ & $\checkmark$ & 0.1944 & 0.2519 \\
        FLUX.2 & $\checkmark$ & $\checkmark$ & $\times$ & 0.1891 & 0.2600 \\
        \rowcolor[gray]{0.90}
        FLUX.2 & $\checkmark$ & $\checkmark$ & $\checkmark$ & \textbf{0.1982} & \textbf{0.2633} \\
        \bottomrule
    \end{tabularx}
\end{table}

\subsection{Quantitative Comparison}

Table~\ref{tab:scene-editing} reports the quantitative comparison across all 20 editing tasks. For edited rendering quality, SculptGS achieves the highest CDS, CS, and 3DC among all compared methods, outperforming the default 3DGS baselines, VIP3DE, the FLUX.2-klein-9B-adapted GaussianEditor$^{*}$ and EditSplat$^{*}$, as well as the 2DGS baseline Edit2MeshGS. For reconstructed mesh quality, 3DGS-based methods yield much higher SCAR, NV, and BER than 2DGS-based methods, while adding single-stage depth supervision in Ours$^{\prime}$ + DA3 degrades both editing and mesh metrics relative to Ours$^{\prime}$. In contrast, our full two-stage SculptGS attains the lowest SCAR, NV, and BER while preserving Stage-1 editing metrics, achieving an effective balance between performance and efficiency at acceptable runtime and memory costs ($\sim$15\,min and $\sim$38\,GB). Consistent with these objective results, Fig.~\ref{fig:user-study} shows that SculptGS ranks first across all four user-study criteria for rendering quality and mesh quality, with its clearest margins in view consistency (90.00\%) and alignment (83.33\%).

Table~\ref{tab:normal-error} and Fig.~\ref{fig:gs-vs-mesh} further evaluate normal-prior alignment. In Table~\ref{tab:normal-error}, Ours$^{\prime}$ + Geometry in Style increases Mean, P50, and P90 angular errors over the coarse mesh Ours$^{\prime}$, whereas MegaSculpt consistently reduces all three metrics, lowering the Mean error to $15.35^\circ$. Fig.~\ref{fig:gs-vs-mesh} further compares pre-extraction Gaussian-stage refinement, namely \emph{GS geometry} and \emph{GS geometry + opacity}, against post-extraction refinement with MegaSculpt across the same 20 editing tasks. Although incorporating normal priors into 2DGS optimization does reduce normal errors relative to Ours$^{\prime}$, the indirect geometric constraint remains insufficient to sculpt fine local details and incurs a higher runtime of $\sim$25\,min. By contrast, MegaSculpt achieves lower Mean, P50, and P90 errors in only $\sim$15\,min, demonstrating clear advantages in both refinement effectiveness and computational efficiency that justify performing detail sculpting after mesh extraction.

\begin{figure}[t]
    \centering
    \includegraphics[width=0.98\columnwidth]{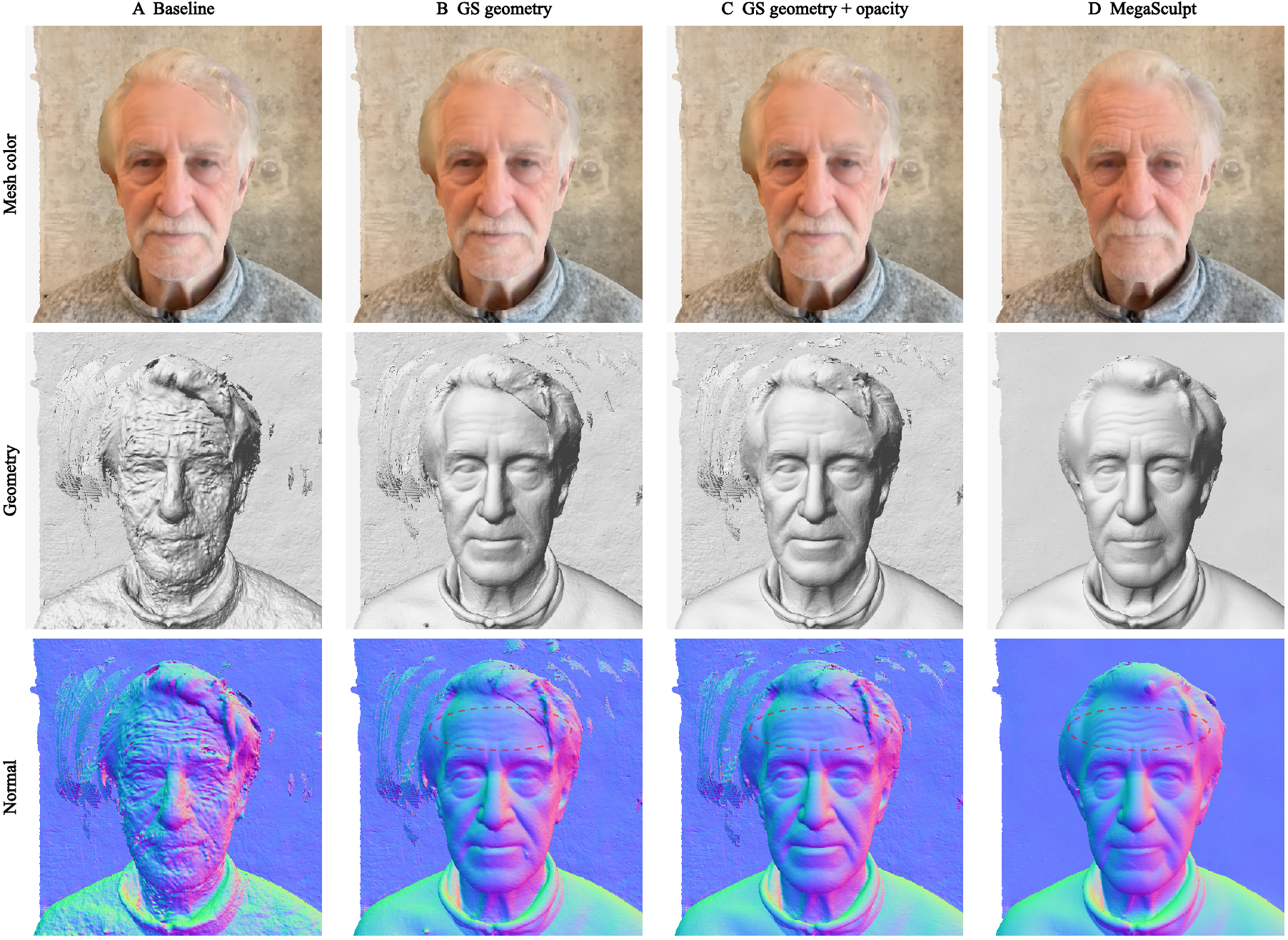}
    \caption{Visual comparison of mesh color, geometry, and normals across refinement stages on the \emph{old man} editing task. Red dashed ovals highlight forehead regions where MegaSculpt sculpts finer local details and cleaner surfaces than the baseline and Gaussian-stage refinement variants.}
    \label{fig:ab-stage}
\end{figure}

\subsection{Qualitative Comparison}

Fig.~\ref{fig:comp} compares edited renderings across challenging tasks. GaussianEditor edits views independently, causing semantic variation and boundary drift, whereas VcEdit and DGE restrict large semantic edits and yield incomplete changes. Although EditSplat$^{*}$ uses the same FLUX.2 prior with multi-view fusion, unresolved view conflicts still introduce local artifacts and color inconsistency. Edit2MeshGS improves overall quality via 2DGS, yet local regions such as facial contours, fur details, and autumn foliage remain blurred or inconsistent. By filtering unreliable edit evidence at the Gaussian level, GEC produces finer and more multi-view consistent edited views.

Figs.~\ref{fig:scene-mesh-comp} and~\ref{fig:mesh-comp} compare the reconstructed meshes. In Fig.~\ref{fig:scene-mesh-comp}, 3DGS-based baselines produce severely fragmented surfaces due to poor surface alignment of 3D Gaussian primitives, while Edit2MeshGS improves completeness via 2DGS yet retains rough surface artifacts; SculptGS yields clean, complete geometry aligned with the edited appearance. In Fig.~\ref{fig:mesh-comp}, the coarse mesh lacks fine local relief because appearance edits are absorbed by color and opacity rather than surface displacement, and unscreened Geometry in Style introduces noisy or distorted deformations. Through distributed screened anchoring, MegaSculpt sculpts finer eyelid and lip contours, toes, and fabric folds while preserving the overall shape.

Fig.~\ref{fig:ab-stage} compares pre-extraction Gaussian-stage refinement with MegaSculpt on the \emph{old man} task. Both \emph{GS geometry} and \emph{GS geometry + opacity} suppress baseline surface noise and recover plausible global structure. However, optimizing geometry indirectly through image-space normal losses imposes insufficient constraints on local details, leaving forehead wrinkles inside the red dashed ovals shallow, and can cause implausible geometric distortions in some Gaussian primitives along the background wall and hair boundaries. In contrast, MegaSculpt directly refines the explicit mesh with screened anchoring, avoiding such distortions while sculpting finer forehead wrinkles and cleaner surfaces.

\begin{table}[t]
    \caption{Module ablation of GEC and MegaSculpt under FLUX.2 across editing and mesh metrics. $\checkmark$/$\times$ indicate enabled/disabled modules.}
    \label{tab:module-ablation}
    \centering
    \footnotesize 
    \setlength{\tabcolsep}{2pt}
    \renewcommand{\arraystretch}{1.08}
    \begin{tabularx}{\columnwidth}{cc*{4}{>{\centering\arraybackslash}X}}
        \toprule
        GEC & MegaSculpt & $\mathrm{CDS}\uparrow$ & $\mathrm{CS}\uparrow$ & $\mathrm{SCAR}\downarrow$ & $\mathrm{NV}\downarrow$ \\
        \midrule
        % Editing-only baseline: FLUX.2 without SV-GEC (Table~\ref{tab:sv-gec-ablation}).
        $\times$ & $\times$ & 0.1887 & 0.2431 & 0.0037 & 39.54\\
        % Coarse-mesh output: Ours' (Table~\ref{tab:scene-editing}).
        $\checkmark$ & $\times$ & 0.1982 & 0.2633 & 0.0039 & 37.75 \\
        % Mesh-only post-processing leaves Gaussian CDS/CS unchanged.
        $\times$ & $\checkmark$ & 0.1887 & 0.2431 & 0.0023 & 37.03\\
        \midrule
        % Complete pipeline: Ours (Table~\ref{tab:scene-editing}).
        \rowcolor[gray]{0.90}
        $\checkmark$ & $\checkmark$ & \textbf{0.1982} & \textbf{0.2633} & \textbf{0.0019} & \textbf{35.67} \\
        \bottomrule
    \end{tabularx}
\end{table}

\begin{figure}[t]
    \centering
    \includegraphics[width=0.98\columnwidth]{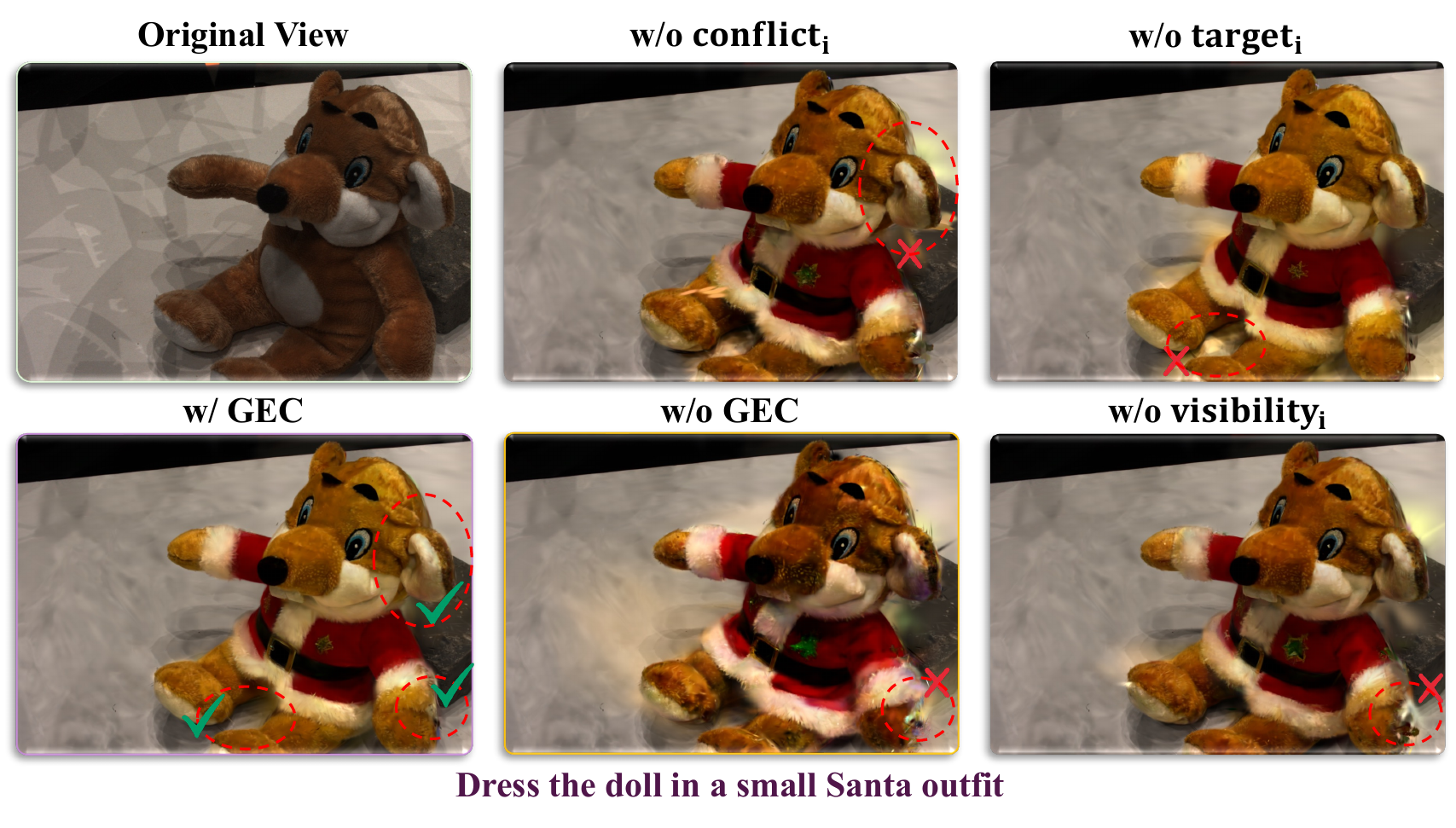}
    \caption{Visual ablation of GEC components on the \emph{Santa outfit} doll edit. Red dashed circles mark local artifacts and background leakage with red crosses, whereas the full GEC configuration yields cleaner boundaries and consistent details marked by green checkmarks.}
    \label{fig:ab-sv-gec}
\end{figure}

\begin{figure}[t]
    \centering
    \includegraphics[width=0.98\columnwidth]{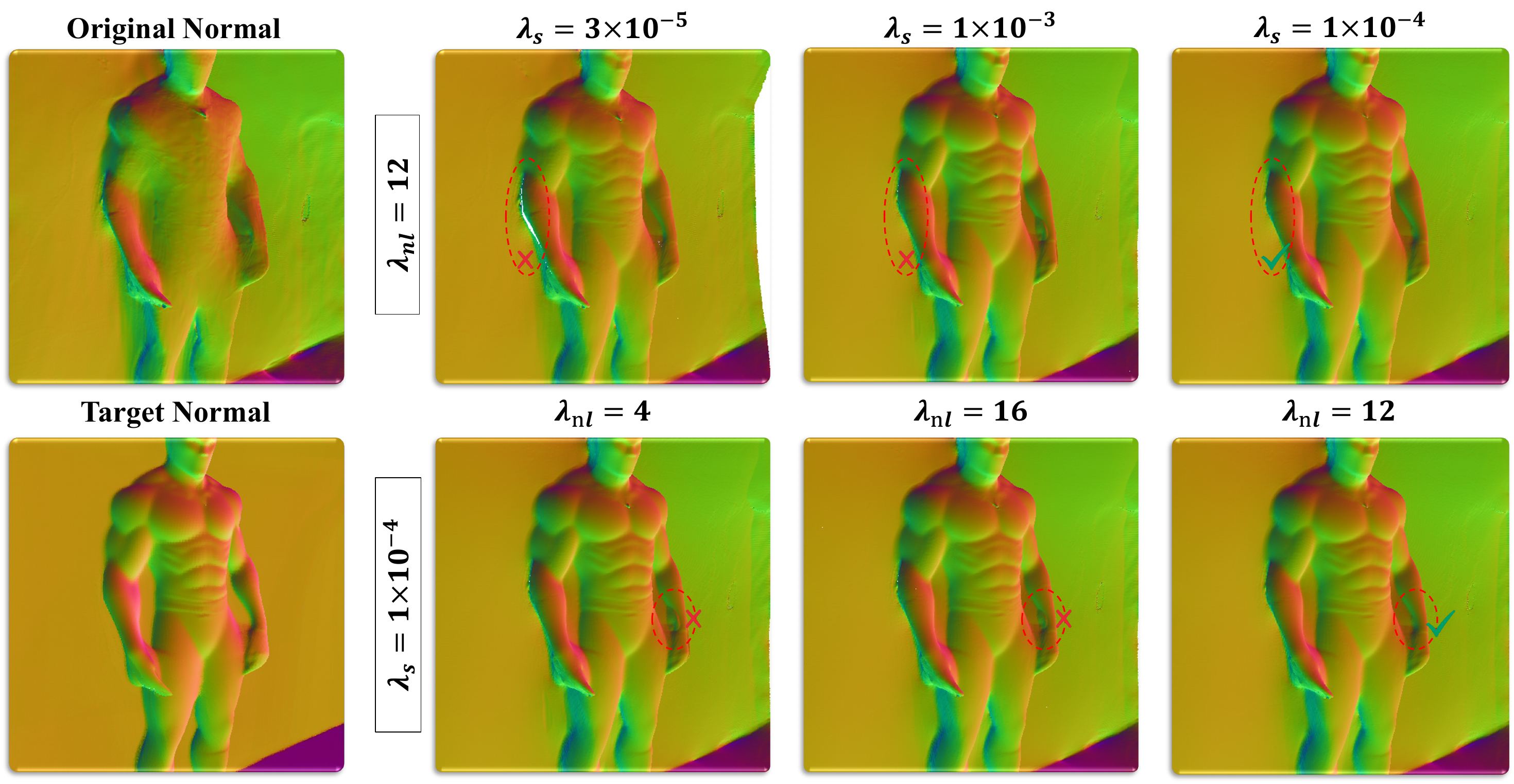}
    \caption{Visual ablation of MegaSculpt hyperparameters via rendered normal maps, varying $\lambda_s$ at $\lambda_{\mathrm{nl}}=12$ in the top row and $\lambda_{\mathrm{nl}}$ at $\lambda_s=10^{-4}$ in the bottom row. Red dashed ovals highlight local arm regions where $\lambda_s=10^{-4}$ and $\lambda_{\mathrm{nl}}=12$ best balance fine detail sculpting and surface stability.}
    \label{fig:ab-scu}
\end{figure}

\subsection{Ablation Study}

Table~\ref{tab:sv-gec-ablation} and Fig.~\ref{fig:ab-sv-gec} validate GEC across editing priors and reliability factors. GEC consistently improves CDS and CS under both IP2P and FLUX.2, demonstrating its generality across 2D priors. As confirmed in Fig.~\ref{fig:ab-sv-gec}, removing $\mathit{target}_i$ causes background leakage, removing $\mathit{visibility}_i$ leaves unstable boundary updates on poorly observed Gaussians, and removing $\mathit{conflict}_i$ allows inconsistent multi-view supervision to induce erroneous parameter updates and local artifacts. Combining all three factors produces the cleanest and most consistent edited appearance.

Table~\ref{tab:module-ablation} verifies the synergy between GEC and MegaSculpt. Using GEC alone improves edited appearance and surface smoothness, yet the coarse mesh still lacks fine local geometry. Applying MegaSculpt without GEC notably improves mesh quality over the baseline, but remains suboptimal because inconsistent supervision induces erroneous Gaussian updates and degrades appearance consistency, weakening the visual guidance for MegaSculpt. Combining both modules achieves the best editing and mesh quality, directly validating that GEC provides more reliable visual guidance for MegaSculpt to sculpt finer meshes.

\begin{figure}[t]
    \centering
    \includegraphics[width=0.98\columnwidth]{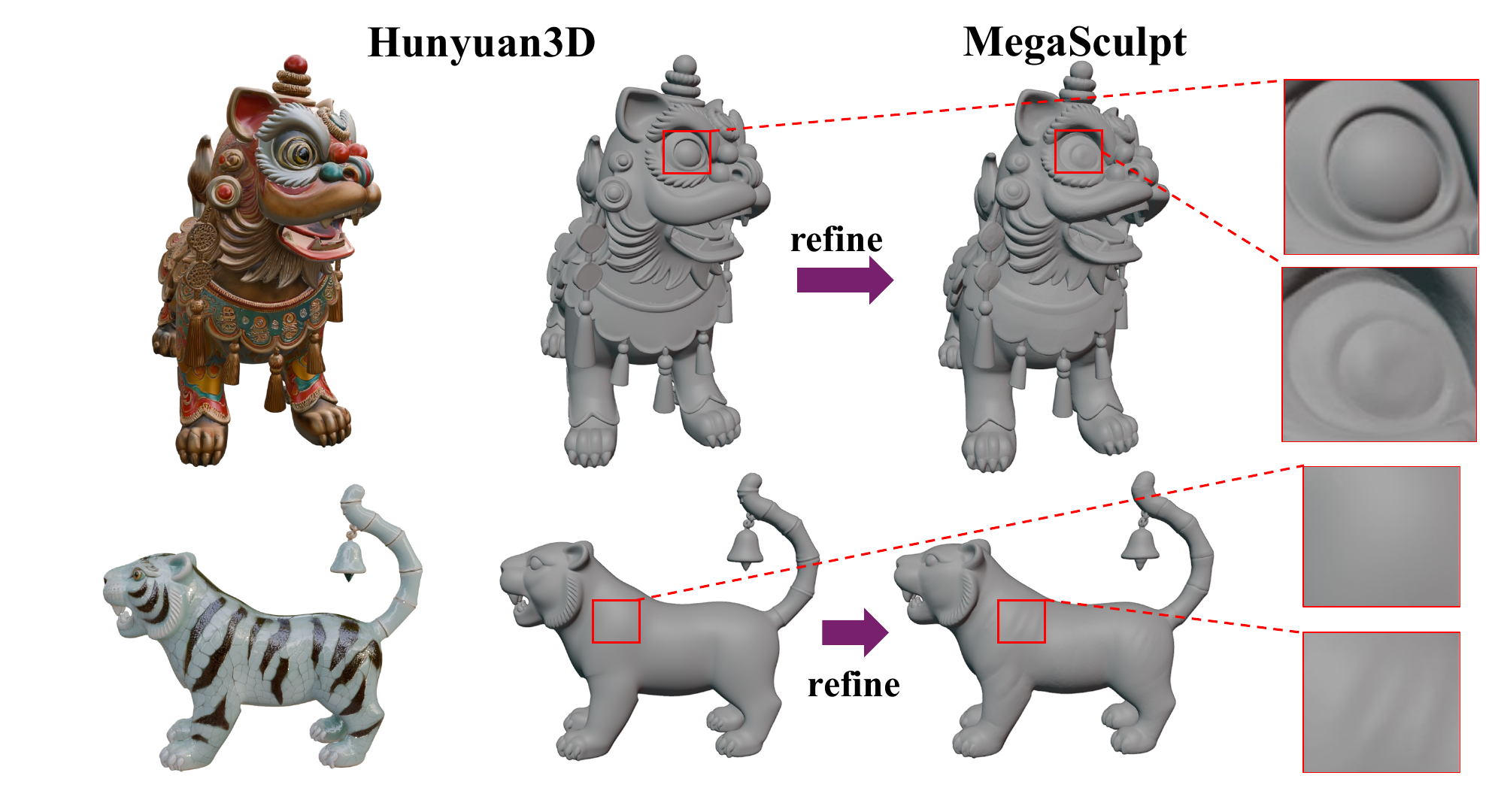}
    \caption{Application of MegaSculpt to textured meshes generated by Hunyuan3D. Magnified insets compare the initial meshes on top with the refined meshes on the bottom, showing that MegaSculpt sculpts finer local geometric details from appearance cues while preserving the overall shape.}
    \label{fig:hunyuan}
\end{figure}

Tables~\ref{tab:lambda-ablation} and~\ref{tab:lambda-nl-ablation}, together with Fig.~\ref{fig:ab-scu}, analyze MegaSculpt hyperparameters. Removing spectral screening with $\lambda_s=0$ causes severe global low-frequency drift and markedly degrades normal alignment across all metrics, confirming the necessity of the spectral screening operator. Among positive values, a small $\lambda_s$ weakens anchoring and causes local boundary drift, whereas a large $\lambda_s$ over-anchors the coarse mesh and suppresses detail sculpting, making $\lambda_s=10^{-4}$ optimal. Likewise, overly small or large $\lambda_{\mathrm{nl}}$ either under-sculpts details or amplifies local noise, with $\lambda_{\mathrm{nl}}=12$ achieving the best balance. Finally, Fig.~\ref{fig:hunyuan} shows that MegaSculpt generalizes to Hunyuan3D \cite{zhao2025hunyuan3d} textured meshes, sculpting finer local geometric details from appearance cues while preserving the overall shape.

\begin{table}[!t]
    \caption{Effect of screened anchor strength $\lambda_s$ on normal angular error ($^\circ$) with $\lambda_{\mathrm{nl}}=12$.}
    \label{tab:lambda-ablation}
    \centering
    \footnotesize
    \setlength{\tabcolsep}{2pt}
    \renewcommand{\arraystretch}{1.08}
    \begin{tabularx}{\columnwidth}{l*{3}{>{\centering\arraybackslash}X}}
        \toprule
        $\lambda_s$ & $\mathrm{Mean}\downarrow$ & $\mathrm{P50}\downarrow$ & $\mathrm{P90}\downarrow$ \\
        \midrule
        $0$ & \fifthcell{24.80} & \fifthcell{17.27} & \fifthcell{55.68} \\
        $3{\times}10^{-5}$ & \thirdcell{15.80} & \bestcell{10.44} & \fourthcell{33.94} \\
        $3{\times}10^{-4}$ & \secondcell{15.47} & \thirdcell{10.82} & \secondcell{32.59} \\
        $1{\times}10^{-3}$ & \fourthcell{15.91} & \fourthcell{11.37} & \thirdcell{33.35} \\
        \rowcolor[gray]{0.90}
        $1{\times}10^{-4}$ & \bestcell{15.35} & \secondcell{10.47} & \bestcell{32.49} \\
        \bottomrule
    \end{tabularx}
\end{table}

\begin{table}[!t]
    \caption{Effect of normal prior weight $\lambda_{\mathrm{nl}}$ on normal angular error ($^\circ$) with $\lambda_s=10^{-4}$.}
    \label{tab:lambda-nl-ablation}
    \centering
    \footnotesize
    \setlength{\tabcolsep}{2pt}
    \renewcommand{\arraystretch}{1.08}
    \begin{tabularx}{\columnwidth}{l*{3}{>{\centering\arraybackslash}X}}
        \toprule
        $\lambda_{\mathrm{nl}}$ & $\mathrm{Mean}\downarrow$ & $\mathrm{P50}\downarrow$ & $\mathrm{P90}\downarrow$ \\
        \midrule
        $4$ & \fourthcell{15.56} & \fourthcell{10.77} & \fourthcell{32.87} \\
        $8$ & \thirdcell{15.43} & \thirdcell{10.58} & \thirdcell{32.68} \\
        $16$ & \secondcell{15.39} & 10.47 & \secondcell{32.65} \\
        \rowcolor[gray]{0.90}
        $12$ & \bestcell{15.35} & \bestcell{10.47} & \bestcell{32.49} \\
        \bottomrule
    \end{tabularx}
\end{table}

\section{Conclusion}

In this paper, we investigated 3D scene editing toward refined mesh generation, where existing methods struggle to translate appearance-level details into explicit surface geometry. To this end, we proposed SculptGS, a 3D scene editing framework that sculpts appearance edits into refined meshes. Building on the coarse mesh, MegaSculpt incorporates visual normal priors into a screened deformation solver, sculpting fine local details into vertex displacements while preserving the overall structure. Complementarily, GEC modulates per-Gaussian updates by multi-view supervision reliability, strengthening visual guidance for MegaSculpt. Extensive evaluations and user studies confirm that SculptGS improves edited appearance quality and mesh quality by 9.3\% and 28.0\% over the corresponding second-best methods with practical efficiency. Further ablation and comparative analyses verify that GEC suppresses erroneous Gaussian updates across 2D priors, while MegaSculpt avoids both unscreened low-frequency drift and pre-extraction Gaussian geometric distortions.

\FloatBarrier
\bibliographystyle{IEEEtran}
\bibliography{SculptGS}

\end{document}